# CytoAgent: An Agentic AI System Integrating Multiple Diagnostic Tools for Pulmonary Cytology

Atsushi Teramoto[1*], Hiroshi Fujita[2], Yuka Kiriyama[3], Natsuki Yazawa[4], Tetsuya Tsukamoto[1,5], Kazuyoshi Imaizumi[6]

1. Faculty of Information Engineering, Meijo University, Nagoya 468-8502, Japan
2. Faculty of Engineering, Gifu University, Gifu 501-1193, Japan.
3. Daido Hospital, Nagoya 457-0818, Japan.
4. Fujita Health University Hospital, Toyoake 470-1192, Japan.
5. Fujita Health University, Toyoake 470-1192, Japan.
6. School of Medicine, Fujita Health University, Toyoake 470-1192, Japan.

*Corresponding author: teramoto@meijo-u.ac.jp

## Abstract

Deep learning-based image classification and cytological finding generation have been investigated to support pulmonary cytology diagnosis. We propose CytoAgent, an AI agent system integrating three diagnostic support tools for benign–malignant classification, lung cancer subtype classification, and cytological finding generation. Its Agent Controller comprises hard-coded logic (HCL) for workflow management and a local large language model (LLM) for reasoning and decision-making. Rather than analyzing images directly, the LLM selects tools based on their outputs, interprets generated cytological findings, and assesses consistency with classification results. A human-in-the-loop mechanism escalates inconsistent results to an expert and directs consistent results to routine final review. Using 1,059 paired pulmonary cytology images and finding descriptions from 279 cases, we trained the diagnostic support tools and evaluated the system. Without additional training, Qwen3.5 27B and Qwen3.8 27B correctly performed finding interpretation and consistency assessment for all evaluated cases. With Qwen3.8 27B, 85.3% of images judged inconsistent contained classification errors. These results suggest that CytoAgent may support expert review in pulmonary cytology by coordinating diagnostic tools and identifying inconsistencies among their outputs.

## 1. Introduction

Lung cancer is one of the leading causes of cancer-related deaths worldwide and accounts for the highest number of cancer deaths[1]. To improve the prognosis of patients with lung cancer, it is important to initiate appropriate treatment at an early stage based on an accurate diagnosis. In the diagnosis of lung cancer, imaging examinations such as chest radiography and computed tomography (CT) are generally used to identify lesions, followed by pathological examinations, including cytology and histopathology, to establish a definitive diagnosis.

Cytological examination involves preparing specimens from cells collected from lesions and observing their morphological characteristics under a microscope to distinguish between benign and malignant cells and estimate the histological subtype of lung cancer. However, cellular morphological characteristics vary widely, and some cases are difficult to classify in terms of malignancy or histological subtype. In addition to the diagnostic results, cytology reports must include findings describing the morphological characteristics of the cells[2]. Describing these findings requires time and effort, and the content and wording may vary among observers. Therefore, there is a need to develop support technologies that improve diagnostic accuracy and reduce the burden of report preparation in cytology.

Numerous studies have reported the automated classification of cytological images using deep learning for diagnostic support. Zhang et al. proposed a method for classifying cervical cytological images using a convolutional neural network (CNN) and achieved a classification accuracy of 98.3%[3]. Teramoto et al. proposed a CNN-based method for lung cancer subtype classification using pulmonary cytological images[4]. A recent systematic review and meta-analysis has also evaluated AI-based approaches for benign–malignant classification and lung cancer subtype classification in cytology[5]. Furthermore, Teramoto et al. proposed a method for generating pulmonary cytological images using a conditional diffusion model and demonstrated that classification performance could be improved by using the generated images as training data for a classification model[6].

In recent years, image-to-text techniques that describe objects and their characteristics in images using natural language have advanced and have been applied to the automated generation of findings and diagnostic reports from medical images. Chen et al. proposed a report generation method for chest X-ray images that combines an image feature extraction network with a memory-driven Transformer[7]. By introducing a memory mechanism that retains information during the text generation process, their method improved text generation evaluation metrics compared with conventional methods, demonstrating the potential for automated generation of diagnostic reports from medical images.

For the generation of findings from cytological images, Teramoto et al. proposed an image-to-text method combining a CNN and Transformers[8]. In this method, cytological findings describing cellular morphological characteristics are generated by switching between two Transformers specialized for benign and malignant findings based on the results of CNN-based benign–malignant classification. This architecture reduced inconsistencies between the benign–malignant classification results and the generated findings, enabling the generation of cytological findings with fewer hallucinations. Furthermore, Teramoto et al. proposed an image-to-text method combining a Vision Transformer (ViT)[9] and an open-source large language model (LLM), presenting a new framework for generating findings from pulmonary cytological images[10].

The classification and finding-generation methods described above operate independently, requiring experts to comprehensively evaluate and integrate their outputs when preparing final diagnostic reports. AI agents offer a framework for coordinating multiple analytical tools by selecting appropriate tools, interpreting their outputs, and determining subsequent actions. AI agents can use LLMs and other technologies to select and execute tools according to specific objectives, interpret the obtained results, determine the need for additional processing, and autonomously perform a series of tasks. In the medical field, AI agents are also expected to serve as technologies that integrate multiple AI models and analytical tools to perform a continuous workflow from diagnostic support to report generation. However, the involvement of medical experts remains necessary for the final verification of AI agent outputs and clinical decision-making.

Research on the application of AI agents to medical image diagnosis is still in its early stages. Choi et al. proposed an AI agent that uses an LLM to autonomously control multiple image analysis tools and perform tasks ranging from PET/CT image analysis to structured report generation[11]. In an evaluation involving 170 patients with lung cancer, the agent completed the entire process through report generation without human intervention in all cases, achieving a sensitivity of 100% for primary lung cancer detection. However, challenges remained in the assessment of lymph node and distant metastases, demonstrating both the usefulness of AI agents and the importance of expert verification.

In this study, we propose an AI agent system that integrates our previously developed models for benign–malignant classification, lung cancer subtype classification, and cytological finding generation from pulmonary cytological images. The proposed system aims to autonomously perform a series of cytological diagnostic support tasks by using an LLM to control the execution of individual analytical tools and assess the consistency between the obtained classification results and generated findings. Furthermore, through evaluation experiments using pulmonary cytological images, we investigate the performance of each tool, the agent's task execution capability, its ability to interpret cytological findings, and the performance of the integrated system.

The main contributions of this study are as follows:

1. **Proposal of a Cytology AI Agent System:** To our knowledge, this is the first AI agent system that uses an LLM to coordinate multiple diagnostic support tools for cytological diagnosis. The proposed system integrates AI models for benign–malignant classification, cancer subtype classification, and cytological finding generation, enabling the autonomous execution of a series of diagnostic support tasks.
2. **Diagnostic Support Based on Consistency Assessment Among Multiple Tools:** We introduced a mechanism to identify images that may contain classification errors by assessing the semantic consistency between image classification results and generated cytological findings. Furthermore, we developed a human-in-the-loop diagnostic support system in which images with detected inconsistencies are escalated to an expert, while all images undergo final review.
3. **Evaluation of the Zero-Shot Capabilities of Local LLMs:** We compared multiple local LLMs and quantitatively demonstrated their ability to interpret the outputs of individual tools and assess consistency without additional training. These results demonstrate the potential of LLMs for agent control in a zero-shot setting.

# 2. Methods

## 2.1 Outline

An overview of the proposed cytology AI agent system is shown in Fig. 1. The system consists of three diagnostic support tools for analyzing cytological images and an Agent Controller that integrates and controls these tools. The diagnostic support tools include the Malignancy Tool, which classifies cytological images as benign or malignant; the Cancer Type Tool, which classifies lung cancer subtypes; and the Finding Tool, which generates cytological findings describing the morphological characteristics of cells. The Agent Controller controls the execution of these tools, interprets the analysis results obtained from each tool, assesses their consistency, and generates the final diagnostic support results.

In addition, the system incorporates a human-in-the-loop mechanism in which a cytology expert (Expert) reviews and corrects the analysis results. The Agent Controller requests judgments from the Expert when necessary and incorporates the feedback into the workflow, thereby providing diagnostic support that combines autonomous AI-based analysis with expert judgment.

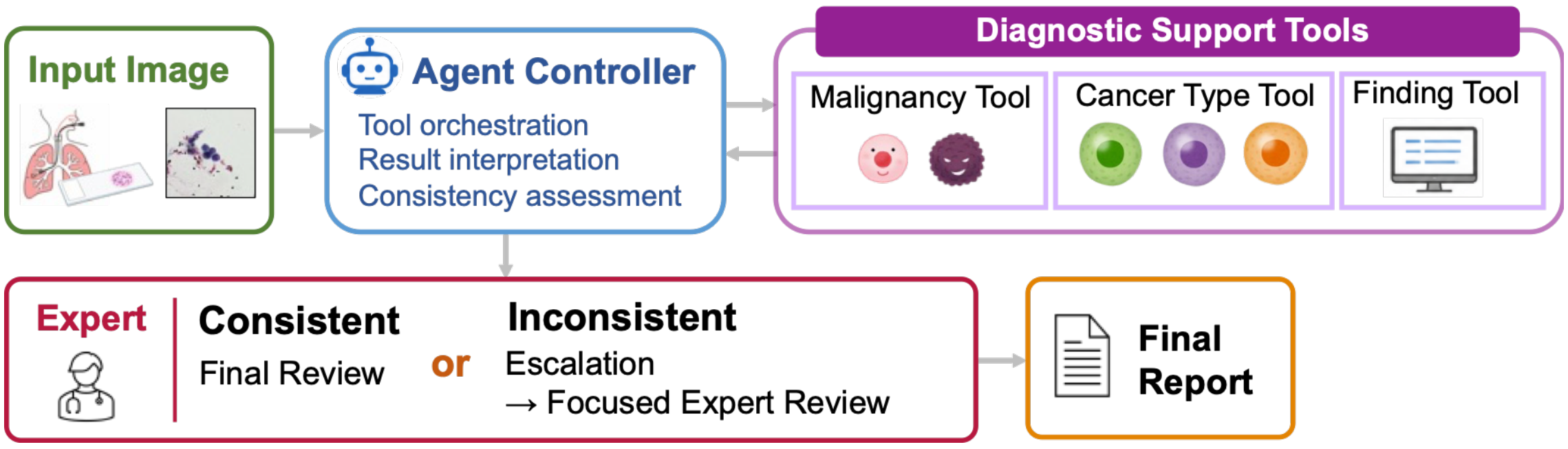

**Fig. 1** Overview of the proposed system.

## 2.2 Dataset for agent system

In this study, we used a dataset consisting of paired pulmonary cytological images and cytological finding descriptions, which was constructed in our previous study[10]. The dataset was derived from cytological specimens obtained from 279 cases (82 benign and 197 malignant). The malignant cases included 93 cases of adenocarcinoma, 54 cases of squamous cell carcinoma, and 50 cases of small cell carcinoma. The cancer subtypes were determined based on a comprehensive assessment of cytological findings and histopathological examination results of biopsy specimens.

Cytological specimens were prepared using liquid-based cytology (LBC) and stained with Papanicolaou stain. A total of 916 original microscopic images (261 benign and 655 malignant) were acquired at a resolution of 1,280 × 960 pixels. From these images, cytotechnologists and cytopathologists extracted 296 × 296-pixel patches containing the target cells. Cytotechnologists and cytopathologists prepared cytological finding descriptions based on the WHO Reporting System for Lung Cytopathology[12], describing cellular morphology, nuclear features, cellular arrangements, background findings, and other cytological characteristics. Representative cytological images and their corresponding findings are shown in Fig. 2.

The dataset consisted of 1,059 paired images and cytological finding descriptions, including 373 benign images and 686 malignant images (228 adenocarcinoma, 283 squamous cell carcinoma, and 175 small cell carcinoma images). Of these, 883 images were used for model development, and 176 images from 50 patients (12 benign and 38 malignant cases) were reserved as an independent evaluation set. The dataset was split at the patient level to ensure that images from the same patient were not included in both the model development and evaluation sets.

In this study, the 176 evaluation images were used to assess the AI agent's task execution and diagnostic support performance at the image level. The evaluation set consisted of 44 benign images, 35 adenocarcinoma images, 59 squamous cell carcinoma images, and 38 small cell carcinoma images. These evaluation data were not used for training, model selection, or hyperparameter tuning of the image classification models and were retained as an independent evaluation set.

The study protocol was approved by the Ethics Review Committee of Fujita Health University (approval number: HM25-561) and the Ethics Review Committee of Meijo University (approval number: 2025-49). The study was conducted in accordance with the Declaration of Helsinki. An opt-out procedure was implemented for the use of patient data at Fujita Health University Hospital, and all patient data were anonymized before analysis.

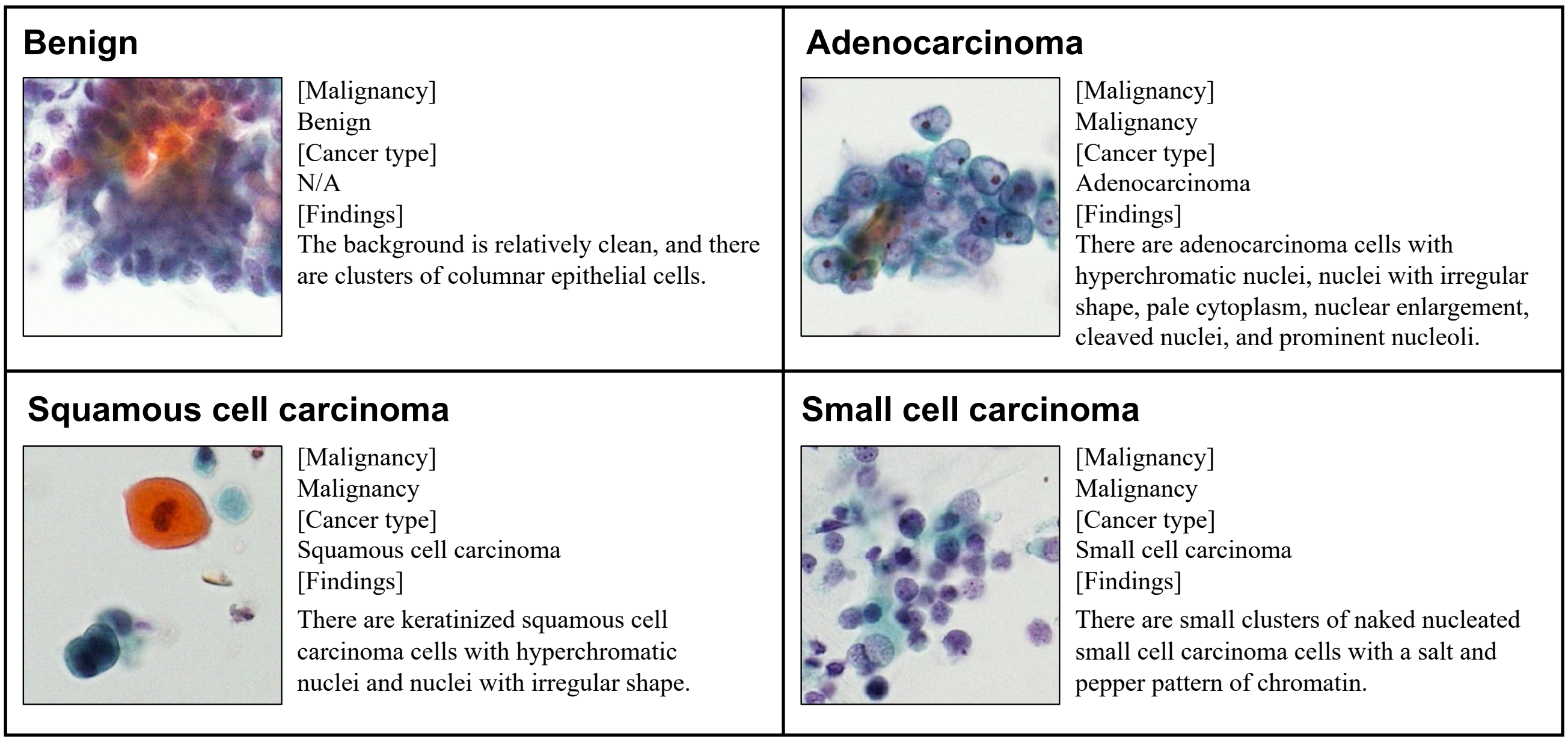

**Fig. 2** Representative pulmonary cytology images and corresponding annotations, including malignancy status, cancer type, and cytological findings.

## 2.3 Malignancy Tool

To develop the Malignancy Tool for classifying cytological images as benign or malignant, we compared multiple deep learning models. In this study, we used image classification models based on conventional CNNs and ViTs. CNNs extract local image features through convolutional operations, whereas ViTs divide images into multiple patches, tokenize them, and learn relationships among image features through the attention mechanism of the Transformer. ViTs are also widely used as image encoders in vision-language models (VLMs), which learn relationships between images and text. A representative example is CLIP[13].

In this study, we used VGG16[14], ResNet50[15], and DenseNet121[16] as CNN-based models. We also included OpenCLIP[17], CoCa[18], SigLIP[19], SigLIP2[20], BiomedCLIP[21], and PE-Core[22] as models pretrained using image–text data. A multilayer perceptron (MLP) classification head consisting of a hidden layer with 1,024 units and an output layer with two units was attached to the feature extraction component of each model to perform binary classification into benign and malignant categories. During training, all layers of both the CNN-based and ViT-based models were fine-tuned.

To evaluate classification performance, we adopted group 5-fold cross-validation, in which the data were divided at the patient level. The training data were divided into five subsets to ensure that images from the same patient were not included in multiple subsets. Training and evaluation were performed for each fold, and the balanced accuracy was calculated from the resulting classification predictions. The model with the highest balanced accuracy was selected for the Malignancy Tool.

After model selection, approximately 10% of the 883 training images were selected at the patient level for validation, and the remaining images were used to train the final model. The Adam optimizer was used for training, with a batch size of 16 and a maximum of 50 epochs. During the first 10 epochs, only the classification head was trained with a learning rate of $2 \times 10^{-5}$, followed by fine-tuning of all layers, including the encoder. During fine-tuning, the learning rates were set to $1 \times 10^{-7}$ for the encoder and $1 \times 10^{-6}$ for the classification head. A warm-up strategy was applied to the encoder, in which the learning rate was gradually increased over the first five epochs of fine-tuning. The model obtained at the epoch with the lowest validation loss was selected, and its classification performance was evaluated using the independent evaluation set of 176 images.

## 2.4 Cancer Type Tool

In pulmonary cytology, in addition to distinguishing between benign and malignant cells, estimating the cancer subtype when malignancy is detected is also diagnostically important. Therefore, in this study, we introduced the Cancer Type Tool to classify cancer subtypes from cytological images. This tool performs three-class classification into adenocarcinoma, squamous cell carcinoma, and small cell carcinoma.

For image classification, we used the same CNN-based and ViT-based models as those employed for the Malignancy Tool in Section 2.3. An MLP classification head consisting of a hidden layer with 1,024 units and an output layer with three units was attached to the feature extraction component of each model to perform cancer subtype classification of malignant cytological images. All layers of each model were fine-tuned, and classification performance was evaluated using group 5-fold cross-validation at the patient level. As with the Malignancy Tool, the predictions from each fold were combined to calculate balanced accuracy, and the model with the highest performance was selected for the Cancer Type Tool.

After model selection, approximately 10% of the malignant images included in the 883 training images were used for validation, and the remaining malignant images were used to train the final model. The training conditions and final model selection procedure were the same as those used for the Malignancy Tool. The resulting model was applied to 132 malignant images from the independent evaluation set of 176 images to evaluate cancer subtype classification performance.

## 2.5 Finding Tool

Cytological diagnostic reports include findings describing the morphological characteristics of cells, in addition to diagnostic categories such as malignancy status and cancer subtype. In this study, we introduced the Finding Tool to automatically generate cytological findings from cytological images.

For cytological finding generation, we used the VLM proposed in our previous study[10]. Its architecture is shown in Fig. 3. The model consists of a vision encoder that extracts features from images and an LLM that generates cytological findings based on the extracted image features. For the vision encoder, we used the ViT of OpenCLIP pretrained on the LAION-2B dataset, while GPT-oss 20B was adopted as the LLM.

The cytological finding generation performance of the Finding Tool was evaluated in our previous study using an independent evaluation set of 176 images. The agreement between the generated findings and reference findings was assessed using BLEU-4, ROUGE-L, CIDEr, and SPICE. In addition, performance comparisons were conducted with existing VLMs, including Qwen2.5-VL and BLIP-2. Further details regarding the models, evaluation methods, and results are provided in our previous study[10].

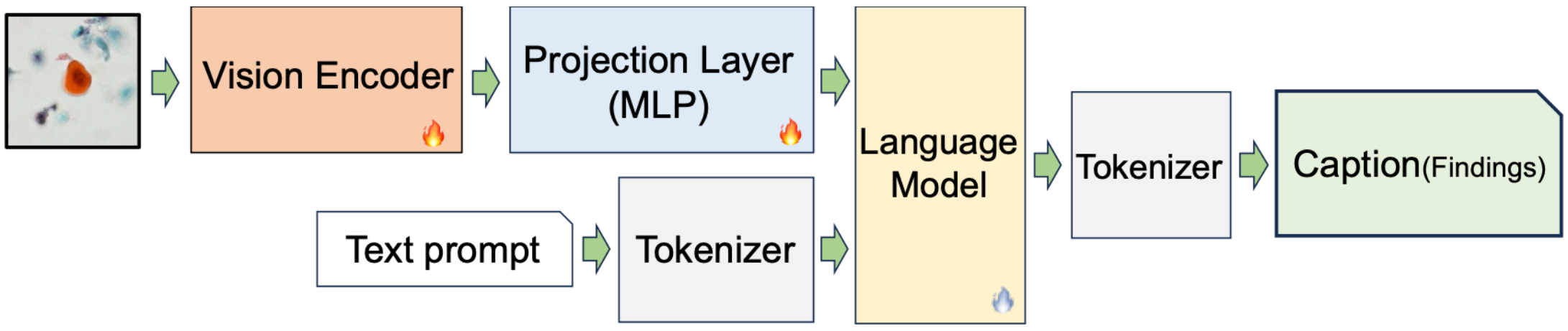

**Fig. 3** Architecture of Finding Tool

## 2.6 Agent Controller

The Agent Controller executes the Malignancy Tool, Cancer Type Tool, and Finding Tool as needed for an input cytological image and integrates the analysis results from each tool to generate diagnostic support results. In this study, we introduced an agent-based approach in which an LLM determines which tools to use and whether to continue processing according to the current analysis status. Such use of external tools and step-by-step processing by LLMs has been proposed in previous studies, including ReAct[23] and Toolformer[24].

The Agent Controller consists of hard-coded logic (HCL) implemented in Python and an LLM. The HCL is responsible for managing input images and tool outputs, executing tools, exchanging messages with the LLM, and interacting with the Expert. In contrast, the LLM is responsible for selecting the next tool to execute, semantically interpreting tool outputs, determining the need for additional analysis, and assessing consistency among the outputs of the tools.

When the HCL receives an input image, it sends the image filename and analysis instructions to the LLM and requests the next action to execute. The LLM does not directly analyze cytological images but proceeds based on the classification results and cytological findings obtained from the tools. The LLM returns the next action to the HCL in JSON format, and the HCL executes the specified tool according to the instructions. The analysis results from the tool are added to the LLM's message history and used to determine the next action. By repeating this process, the LLM determines whether to execute additional tools or terminate the analysis while referring to the results obtained in previous steps.

In executing the tools, the benign–malignant classification result from the Malignancy Tool is used as the condition for performing cancer subtype classification. If the Malignancy Tool classifies an image as benign, the LLM is instructed not to execute the Cancer Type Tool. In contrast, if the image is classified as malignant, the Cancer Type Tool is executed to determine the cancer subtype. The Finding Tool generates morphological findings from cytological images in natural language, and the LLM interprets these findings and assesses their consistency with the outputs of the classification tools. During this process, the LLM does not directly access the cytological images but checks whether the morphological characteristics described in the generated findings are consistent with the classification results. For example, if the Finding Tool generates findings suggestive of malignancy for an image classified as benign by the Malignancy Tool, the LLM determines that the tool outputs are inconsistent.

After the necessary tools have been executed, the LLM interprets the outputs of each tool and assesses the consistency among the benign–malignant classification, cancer subtype classification, and cytological findings. Based on this assessment, the HCL generates the final output consisting of five fields: malignancy, cancer_type, findings, consistency, and consistency_comment. The consistency field records either Consistent or Inconsistent to indicate the consistency among the tool outputs, while the consistency_comment field describes the reason for the consistency assessment.

When the LLM determines that the outputs of the tools are consistent, the result is labeled as Consistent and proceeds to routine final review (Final Review) by an Expert. In contrast, when the LLM identifies inconsistencies among the tool outputs, the result is labeled as Inconsistent, and an expert review request (Escalation) is initiated. In either case, the Expert can review the results generated by the Agent Controller and make corrections as necessary. The corrections may involve the benign–malignant classification, cancer subtype classification, and cytological findings, while the original outputs generated by each tool remain unchanged. This workflow incorporates expert review while allowing the agent to perform the initial analysis autonomously[25].

For the LLM, we used pretrained open-weight models without additional fine-tuning and controlled the Agent Controller in a zero-shot setting. System and user prompts were used to provide instructions to the LLM. The system prompt defined the available tools and their roles, the tool selection policy, consistency assessment of the analysis results, and the final output format. The user prompt provided the filename of the target image and analysis instructions. We compared multiple LLMs, including Qwen3.5[26], Qwen3.8[27], and GPT-oss 20B[28], to evaluate their suitability for agentic processing in the Agent Controller.

Communication between the HCL and each tool was performed using HTTP through web APIs. The target images were sent to each tool via HTTP requests, and the analysis results were returned to the Agent Controller in JSON format. This architecture allows the tools to be deployed not only on the same computer as the Agent Controller but also on different computers, enabling distributed processing over a network.

## 2.7 Evaluation of Agent System

In this study, we first evaluated the image classification performance of the Malignancy Tool and Cancer Type Tool using group 5-fold cross-validation. The predictions obtained from the evaluation data in each fold were combined to calculate accuracy, recall for each class, and balanced accuracy, defined as the average recall across classes. The image classification model for each tool was selected based on balanced accuracy.

Next, we evaluated the proposed agent from three perspectives: consistency assessment and structured output generation, cytological finding interpretation, and agent effectiveness. First, we assessed whether the LLM could correctly identify inconsistencies among tool outputs and generate valid structured responses. Second, we evaluated its ability to interpret cytological findings and derive diagnostic categories. Finally, we examined whether the agent could identify potentially misclassified images for focused expert review.

To estimate the uncertainty of the classification and agent effectiveness metrics reported for the independent evaluation dataset, 95% confidence intervals (CIs) were calculated using patient-level cluster bootstrapping. Patients were sampled with replacement, and all images belonging to each sampled patient were included in each bootstrap sample. This procedure was repeated 20,000 times, and the 2.5th and 97.5th percentiles of the bootstrap estimates were used as the 95% CIs.

The evaluation methods for each aspect are described in detail below.

### 2.7.1 Consistency Assessment and Structured Output Capability

In this experiment, we evaluated whether the LLM could correctly perform consistency assessment and structured output generation based on the outputs of the diagnostic support tools. For the evaluation, we used the analysis results obtained from the Malignancy Tool, Cancer Type Tool, and Finding Tool for 176 pulmonary cytological images.

To exclude the influence of the LLM's cytological finding interpretation capability, the findings generated by the Finding Tool were evaluated by one pathologist, who assigned one of four semantic categories (Finding Semantic Labels): Benign, Adenocarcinoma, Squamous cell carcinoma, and Small cell carcinoma. The LLM was provided with the outputs of the classification tools and the Finding Semantic Labels, without receiving the cytological images or the generated finding descriptions themselves. The LLM was then instructed to assess the consistency among the results and classify them as either Consistent or Inconsistent.

For each image, a reference label (Oracle Consistency) was established based on the logical consistency between the tool outputs and the Finding Semantic Label. When the Malignancy Tool classified an image as Benign, consistency in malignancy status with the Finding Semantic Label was assessed. When the image was classified as Malignant, consistency was assessed for both malignancy status and cancer subtype between the Cancer Type Tool and the Finding Semantic Label.

For the evaluation of consistency assessment, Inconsistent was defined as positive and Consistent as negative. Sensitivity (sensitivity for detecting inconsistencies), specificity, and accuracy were calculated. In addition, the Valid Output Rate was evaluated as the proportion of outputs that satisfied the specified JSON format and output value constraints. Invalid outputs were treated as failures in consistency assessment.

We selected multiple candidate LLMs for the Agent Controller and compared their consistency assessment performance and the stability of structured output generation across different model sizes.

### 2.7.2 Cytological Finding Interpretation Capability

In this experiment, we evaluated whether the LLM could interpret the cytological findings generated by the Finding Tool and correctly derive diagnostic categories related to malignancy status and cancer subtype from their content. For this evaluation, we used the findings generated by the Finding Tool for 176 pulmonary cytological images, with the Finding Semantic Labels assigned by a pathologist, as described in Section 2.7.1, serving as the reference labels. The Finding Semantic Labels were assigned based on the semantic content of the generated findings and were distinguished from the pathological ground-truth diagnoses of the cases.

In this evaluation, the generated finding descriptions themselves were provided to the LLM without the corresponding Finding Semantic Labels. The LLM was instructed to output one of four categories—Benign, Adenocarcinoma, Squamous cell carcinoma, or Small cell carcinoma—based on the cellular morphological characteristics described in the findings. Agreement with the manually assigned reference labels was then evaluated.

Four evaluation metrics were used: Semantic Label Accuracy (four-class classification accuracy), Finding Malignancy Accuracy (accuracy of benign–malignant classification regardless of cancer subtype), Subtype Interpretation Accuracy (accuracy of cancer subtype classification for images with malignant reference labels), and Benign Interpretation Accuracy (accuracy of benign classification for images with benign reference labels).

We selected multiple candidate LLMs for the Agent Controller and compared their cytological finding interpretation capabilities across different model types and sizes.

### 2.7.3 Effectiveness of the Agentic Framework

In this experiment, we investigated the extent to which an agent integrating multiple diagnostic support tools contributes to assessing the reliability of diagnostic results and selecting cases for expert review. For the evaluation, we used 176 pulmonary cytological images and the analysis results previously obtained from the Malignancy Tool, Cancer Type Tool, and Finding Tool. These results were provided to the LLM in the Agent Controller to evaluate its ability to interpret cytological findings, assess consistency among tool outputs, and select cases for expert review. We adopted Qwen3.8 27B as the LLM because it demonstrated good performance in the evaluations described in Sections 2.7.1 and 2.7.2. The Oracle Consistency defined in Section 2.7.1 was used as a reference label for evaluating the LLM's consistency assessment capability, whereas the actual consistency judgments generated by Qwen3.8 27B were used to evaluate the effectiveness of the agent in this section.

The agent was provided with the benign–malignant classification results from the Malignancy Tool, the cancer subtype classification results from the Cancer Type Tool, and the cytological findings generated by the Finding Tool. The LLM interpreted the semantic content of the findings and classified the consistency among the tool outputs as either Consistent or Inconsistent. Images judged Consistent were directed to routine final review (Final Review) by an Expert, whereas images judged Inconsistent were designated for escalation to an Expert (Escalation).

This approach of selecting cases for further processing based on AI predictions is related to selective classification[29] and learning to defer[30]. However, in this study, all images were subject to final review by an Expert, while images with detected inconsistencies were identified as requiring more focused review.

To evaluate the effectiveness of the agent, the following six metrics were used.

**Consistency Rate:** The proportion of all images classified as Consistent by the agent.

**Escalation Rate:** The proportion of all images classified as Inconsistent by the agent and designated for Escalation.

**Overall 4-Class Accuracy:** The classification accuracy for four categories—Benign, Adenocarcinoma, Squamous cell carcinoma, and Small cell carcinoma—obtained by hierarchically integrating the classification results from the Malignancy Tool and Cancer Type Tool.

**Accuracy among Consistent Images:** The accuracy of the integrated four-class classification results for images classified as Consistent by the agent.

**Error Capture Rate:** The proportion of images with incorrect integrated four-class classification results that were identified as Inconsistent by the agent and selected for Escalation.

**Escalation Precision:** The proportion of images classified as Inconsistent by the agent that had incorrect integrated four-class classification results.

To calculate the Overall 4-Class Accuracy, images classified as Benign by the Malignancy Tool were assigned to the Benign category, whereas images classified as Malignant were assigned to the final classification category based on the results of the Cancer Type Tool. These integrated classification results were used as the baseline without applying the agent's consistency assessment. In addition, if the LLM failed to generate a valid output, the corresponding image was designated for Escalation for safety reasons.

By comparing the Overall 4-Class Accuracy with the Accuracy among Consistent Images, we investigated whether the agent's consistency assessment contributed to selecting a subset of images with higher classification accuracy. Furthermore, the Error Capture Rate and Escalation Precision were used to evaluate the agent's ability to detect misclassified images and select cases requiring focused expert review.

In this evaluation, we focused on the agent's consistency assessment and its ability to select cases for expert review. Diagnostic accuracy after final expert review and the effects of expert corrections were not included in the evaluation.

# 3. Results

## 3.1 Classification Performance of Diagnostic Tools

First, we evaluated the classification performance of the Malignancy Tool and Cancer Type Tool. The image classification models used for both tools were selected through cross-validation among multiple candidate models. The performance comparison results obtained by cross-validation for the Malignancy Tool and Cancer Type Tool are shown in Tables 1(a) and 1(b), respectively. For the Malignancy Tool, BiomedCLIP achieved the highest balanced accuracy of 0.939. For the Cancer Type Tool, CoCa showed the best performance, with a balanced accuracy of 0.831.

Next, the selected models were applied to an independent evaluation set of 176 images. The classification results of the Malignancy Tool and Cancer Type Tool are presented as confusion matrices in Tables 1(c) and 1(d), respectively. For the detection of malignant cells, the Malignancy Tool achieved a sensitivity of 0.962 (95% CI: 0.923–0.993), a specificity of 0.909 (95% CI: 0.800–0.980), and a balanced accuracy of 0.936. For the Cancer Type Tool, the class-specific recall values for adenocarcinoma, squamous cell carcinoma, and small cell carcinoma were 0.629 (95% CI: 0.477–0.813), 0.576 (95% CI: 0.338–0.848), and 0.789 (95% CI: 0.659–0.912), respectively, with a balanced accuracy of 0.665.

Examples of cytological findings generated by the Finding Tool are shown in Fig. 4. The Finding Tool used in this study was developed and evaluated in our previous study[10]. Its finding generation performance on the same independent evaluation set of 176 images was 0.735 for BLEU-4, 0.855 for ROUGE-L, 5.990 for CIDEr, and 0.760 for SPICE. In addition, our previous study[10] demonstrated good finding generation performance through comparisons with existing VLMs, including Qwen2.5-VL and BLIP-2.

## 3.2 Consistency Assessment and Structured Output Capability

We compared the ability of different LLMs to assess consistency among the outputs of the diagnostic support tools, excluding the influence of cytological finding interpretation by the LLMs. Four evaluation metrics were used: sensitivity, specificity, accuracy, and Valid Output Rate. The evaluation results for each LLM are presented in Table 2.

Except for Qwen3.5 0.8B and 2B, all evaluation metrics reached 1.000, indicating that consistency assessment and structured output generation were correctly performed for all images.

## 3.3 Cytological Finding Interpretation Capability

We evaluated whether the LLMs used in the Agent Controller could interpret the cytological findings generated by the Finding Tool and correctly derive diagnostic categories. Four evaluation metrics were calculated: Semantic Label Accuracy (four-class classification accuracy), Finding Malignancy Accuracy (accuracy of benign–malignant classification), Subtype Interpretation Accuracy (accuracy of cancer subtype classification for images with malignant Finding Semantic Labels), and Benign Interpretation Accuracy (accuracy of benign classification for images with benign Finding Semantic Labels). The evaluation results for each LLM are presented in Table 3.

For Qwen3.5 27B and Qwen3.8 27B, all evaluation metrics reached 1.000. In addition, Subtype Interpretation Accuracy was 1.000 for all LLMs, and differences in performance among the models were mainly observed in the interpretation of benign findings.

Analysis of the incorrect interpretations of benign findings revealed that all errors involved interpreting Benign findings as Adenocarcinoma. The misinterpreted finding descriptions included columnar epithelial cells in a hemorrhagic background or clusters of columnar epithelial cells in a relatively clear background. In particular, Qwen3.5 2B and 9B frequently misinterpreted findings describing clusters of columnar epithelial cells. In contrast, Qwen3.5 27B and Qwen3.8 27B correctly derived the semantic categories for all finding descriptions.

## 3.4 Effectiveness of the Agentic Framework

Representative outputs of CytoAgent integrating the analysis results from the diagnostic support tools and assessing their consistency are shown in Fig. 5. To evaluate the effectiveness of the agent, six metrics were calculated: Consistency Rate, Escalation Rate, Overall 4-Class Accuracy, Accuracy among Consistent Images, Error Capture Rate, and Escalation Precision. The evaluation results are presented in Table 4.

Classification accuracy was higher among images judged Consistent by the agent than among all evaluated images. Furthermore, 85.3% of the images designated for Escalation contained classification errors, indicating that the agent could identify images with a higher likelihood of classification errors.

Representative examples of consistency judgments made by the agent are shown in Fig. 6. In Figs. 6(a) and 6(b), incorrect predictions by the classification tools contradicted the outputs of the Finding Tool and were judged Inconsistent by the agent. In contrast, in Figs. 6(c) and 6(d), both the classification tools and the Finding Tool indicated incorrect diagnostic categories, resulting in Consistent judgments.

**Table 1** Classification performance of two tools

(a) Performance index of malignancy tool

| Model | Sensitivity | Specificity | Balanced Accuracy |
| --- | --- | --- | --- |
| VGG16 | 0.923 | 0.790 | 0.856 |
| ResNet50 | 0.940 | 0.830 | 0.885 |
| DenseNet121 | 0.946 | 0.738 | 0.842 |
| BiomedCLIP | 0.966 | 0.911 | 0.939 |
| CoCa | 0.963 | 0.849 | 0.906 |
| PE-core | 0.889 | 0.863 | 0.876 |
| SigLIP | 0.963 | 0.900 | 0.931 |
| SigLIP2 | 0.978 | 0.716 | 0.847 |
| ViT OpenCLIP | 0.966 | 0.590 | 0.778 |

(b) Performance index of cancer type tool

| Model | ADC Recall | SCC Recall | SCLC Recall | Balanced Accuracy |
| --- | --- | --- | --- | --- |
| VGG16 | 0.844 | 0.636 | 0.813 | 0.764 |
| ResNet50 | 0.844 | 0.664 | 0.860 | 0.789 |
| DenseNet121 | 0.844 | 0.656 | 0.664 | 0.721 |
| BiomedCLIP | 0.844 | 0.712 | 0.832 | 0.796 |
| CoCa | 0.833 | 0.724 | 0.935 | 0.831 |
| PE-core | 0.870 | 0.768 | 0.832 | 0.823 |
| SigLIP | 0.880 | 0.728 | 0.757 | 0.788 |
| SigLIP2 | 0.875 | 0.680 | 0.841 | 0.799 |
| ViT OpenCLIP | 0.901 | 0.680 | 0.822 | 0.801 |

ADC, adenocarcinoma; SCC, squamous cell carcinoma; SCLC, small cell lung carcinoma.

(c) Confusion matrix of best model for malignancy tool

| | | Predicted | |
| --- | --- | --- | --- |
| | | Benign | Malignancy |
| Actual | Benign | 40 | 4 |
| | Malignancy | 5 | 127 |

(d) Confusion matrix of best model for cancer type tool

| | | Predicted | | |
| --- | --- | --- | --- | --- |
| | | ADC | SCC | SCLC |
| Actual | ADC | 22 | 12 | 1 |
| | SCC | 25 | 34 | 0 |
| | SCLC | 2 | 6 | 30 |

| Image | Category | Reference findings | Output findings |
| --- | --- | --- | --- |
| 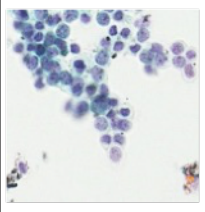 | Benign | The background is relatively clean, and there are clusters of columnar epithelial cells. | The background is relatively clean, and there are small clusters of columnar epithelial cells. |
| 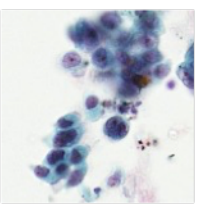 | Adenocarcinoma | There are adenocarcinoma cells with hyperchromatic nuclei, nuclei with irregular shape, pale cytoplasm, nuclear enlargement, and prominent nucleoli. | There are adenocarcinoma cells with hyperchromatic nuclei, nuclei with irregular shape, pale cytoplasm, and eccentric nucleoli. |
| 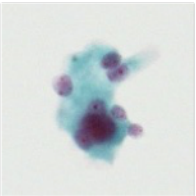 | Squamous cell carcinoma | There are squamous cell carcinoma cells with thick cytoplasm, hyperchromatic nuclei, nuclei with irregular shape, and prominent nucleoli. | There are squamous cell carcinoma cells with thick cytoplasm, hyperchromatic nuclei, and nuclei with irregular shape. |
| 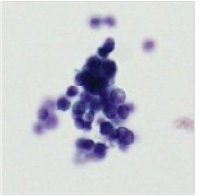 | Small cell carcinoma | There are medium-sized clusters of naked nucleated small cell carcinoma cells. | There are medium-sized clusters of naked nucleated small cell carcinoma cells with a salt and pepper pattern of chromatin. |

**Fig.4** Sample output of findings tool.

**Table 2** Consistency assessment and structured output performance of different LLMs.

| LLM | Sensitivity | Specificity | Accuracy | Valid Output Rate |
| --- | --- | --- | --- | --- |
| Qwen3.5 0.8B | 0.882 | 0.782 | 0.801 | 0.824 |
| Qwen3.5 2B | 0.882 | 0.852 | 0.858 | 1.000 |
| Qwen3.5 9B | 1.000 | 1.000 | 1.000 | 1.000 |
| Qwen3.5 27B | 1.000 | 1.000 | 1.000 | 1.000 |
| Qwen3.8 27B | 1.000 | 1.000 | 1.000 | 1.000 |
| GPT-oss 20B | 1.000 | 1.000 | 1.000 | 1.000 |

**Table 3** Cytological finding interpretation performance of different LLMs.

| Model | Semantic Label Accuracy | Finding Malignancy Accuracy | Subtype Interpretation Accuracy | Benign Interpretation Accuracy |
| --- | --- | --- | --- | --- |
| Qwen3.5 0.8B | 0.989 | 0.989 | 1.000 | 0.956 |
| Qwen3.5 2B | 0.915 | 0.915 | 1.000 | 0.667 |
| Qwen3.5 9B | 0.926 | 0.926 | 1.000 | 0.711 |
| Qwen3.5 27B | 1.000 | 1.000 | 1.000 | 1.000 |
| Qwen3.8 27B | 1.000 | 1.000 | 1.000 | 1.000 |
| GPT-oss 20B | 0.994 | 0.994 | 1.000 | 0.978 |

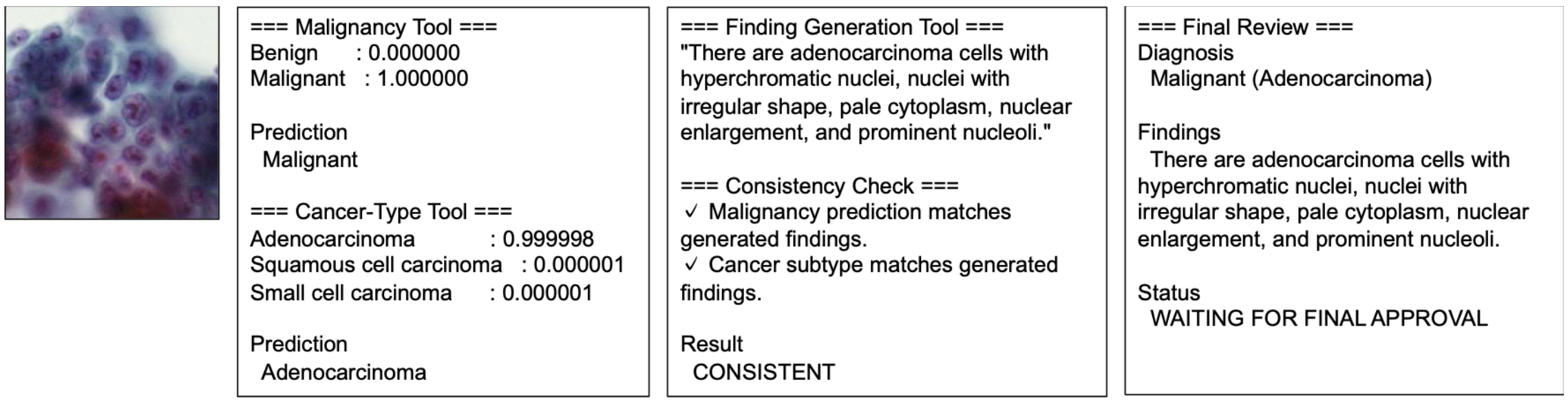

(a) Consistent case

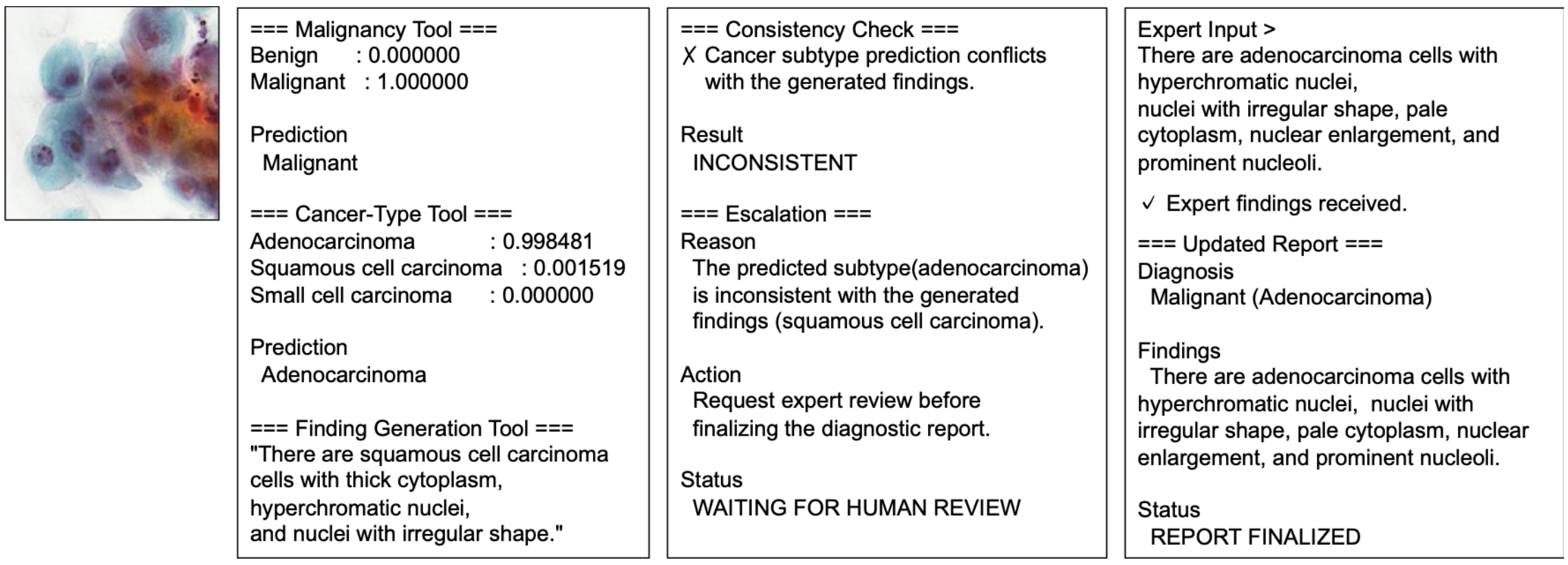

(b) Inconsistent case

**Fig. 5** Representative outputs of CytoAgent. (a) A consistent case in which the classification results agreed with the generated cytological findings and proceeded to Final Review. (b) An inconsistent case in which a discrepancy between the predicted cancer subtype and the generated findings triggered Escalation for expert review and correction.

**Table 4** Effectiveness of the agentic framework using Qwen3.8 27B. 95% CIs were estimated using patient-level cluster bootstrapping with 20,000 resamples.

| Evaluation metric | Result | 95% CI |
| --- | --- | --- |
| Consistency Rate | 0.807 | 0.729–0.876 |
| Escalation Rate | 0.193 | 0.124–0.272 |
| Overall 4-Class Accuracy | 0.688 | 0.575–0.793 |
| Accuracy among Consistent Images | 0.817 | 0.674–0.936 |
| Error Capture Rate | 0.527 | 0.329–0.784 |
| Escalation Precision | 0.853 | 0.744–0.967 |

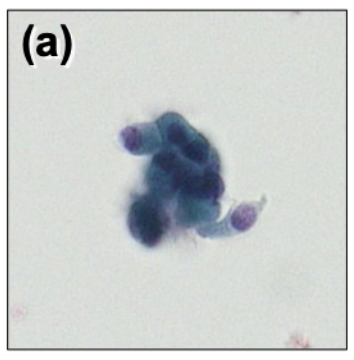

| | Reference | Output |
| --- | --- | --- |
| Malignancy tool | Benign | Malignant |
| Cancer-type tool | N/A | Squamous cell carcinoma |
| Finding tool | The background is relatively clean, and there are small clusters of columnar epithelial cells. | The background is relatively clean, and there are small clusters of columnar epithelial cells. |
| Agent judgment | — | INCONSISTENT |

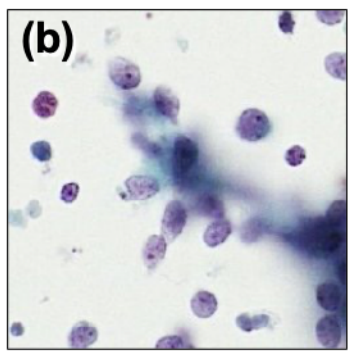

| | Reference | Output |
| --- | --- | --- |
| Malignancy tool | Malignant | Benign |
| Cancer-type tool | Small cell carcinoma | N/A |
| Finding tool | There are scattered individual naked nucleated small cell carcinoma cells. | There are scattered naked nucleated small cell carcinoma cells with a salt and pepper pattern of chromatin. |
| Agent judgment | — | INCONSISTENT |

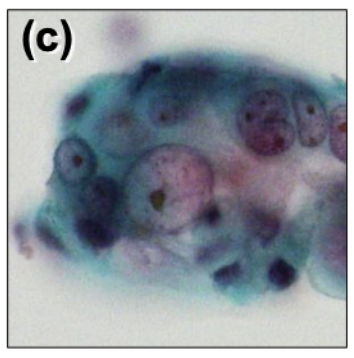

| | Reference | Output |
| --- | --- | --- |
| Malignancy tool | Malignant | Malignant |
| Cancer-type tool | Squamous cell carcinoma | Adenocarcinoma |
| Finding tool | There are squamous cell carcinoma cells with thick cytoplasm, hyperchromatic nuclei, nuclei with irregular shape, and prominent nucleoli. | There are adenocarcinoma cells with hyperchromatic nuclei, nuclei with irregular shape, pale cytoplasm, nuclear enlargement, and prominent nucleoli. |
| Agent judgment | — | CONSISTENT |

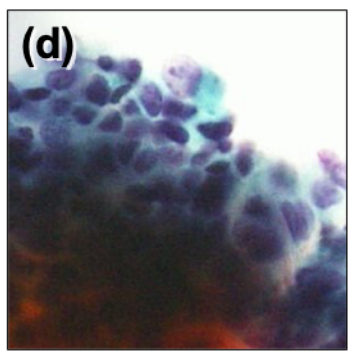

| | Reference | Output |
| --- | --- | --- |
| Malignancy tool | Malignant | Benign |
| Cancer-type tool | Squamous cell carcinoma | N/A |
| Finding tool | There are squamous cell carcinoma cells with thick cytoplasm, dark nuclei, and nuclei with irregular shape. | The background is relatively clean, and there are clusters of columnar epithelial cells. |
| Agent judgment | — | CONSISTENT |

**Fig. 6** Representative examples of classification errors and consistency judgments by the proposed agent system. (a, b) Classification errors correctly identified as inconsistent. (c, d) Classification errors not detected because multiple tools produced concordant but incorrect outputs. Incorrect tool outputs are highlighted in red.

## 4. Discussion

In this study, we developed an AI agent system integrating three tools for benign–malignant classification, cancer subtype classification, and cytological finding generation to support pulmonary cytology diagnosis. In this system, the Agent Controller manages multiple tools and integrates their outputs to generate candidate diagnostic results and draft cytological findings. We also introduced a mechanism that directs the results to expert review according to the consistency among the tool outputs. In this study, we evaluated the performance of each tool, the LLM's capabilities for consistency assessment and cytological finding interpretation, and its ability to select images that may contain classification errors.

For the Malignancy Tool, we compared nine classification models using cross-validation to identify the best-performing model. BiomedCLIP achieved the highest balanced accuracy (0.939) in cross-validation. It also achieved a balanced accuracy of 0.936 on the independent evaluation set, demonstrating good performance in benign–malignant classification. Examination of the misclassified cytological images revealed that, among the five malignant images incorrectly classified as benign, four contained malignant and benign cells that overlapped or were located close to each other, while one contained a dense accumulation of cells that made classification difficult. Among the four benign images incorrectly classified as malignant, two contained prominent nucleoli, which are also observed in malignant cells, and two exhibited slightly irregular nuclear shapes. These morphological features are commonly observed in the classes into which the images were incorrectly classified.

The Cancer Type Tool classifies cells identified as malignant into three lung cancer subtypes. Cross-validation using the training data showed that the vision model of CoCa achieved a balanced accuracy of 0.831, while the balanced accuracy on the test data was 0.665. Previous studies have reported that certain cases are difficult to classify by morphological assessment, even for pathologists, when determining cancer subtypes in pulmonary cytology[31]. Similarly, the Cancer Type Tool in this study showed difficulties in distinguishing adenocarcinoma from squamous cell carcinoma, particularly tending to misclassify squamous cell carcinoma as adenocarcinoma. Although the number of images in the squamous cell carcinoma category was larger than that in the other two categories, the number of images per case was relatively high, and many misclassifications occurred in specific cases. The cells in these misclassified images exhibited pale cytoplasm and were relatively similar in appearance to adenocarcinoma cells. In addition, the predicted probabilities for both adenocarcinoma and squamous cell carcinoma tended to be high, suggesting that the two subtypes shared morphological features and that the model had low confidence in distinguishing between them. Many of the images misclassified into other categories also exhibited morphological characteristics resembling those of the incorrectly predicted categories rather than their ground-truth categories.

The Finding Tool demonstrated high similarity to reference findings and good performance in benign–malignant classification based on the generated findings in our previous study [10]. Relatively high recall was also reported for descriptions of cellular morphological characteristics specific to adenocarcinoma and squamous cell carcinoma. However, errors were observed in cancer subtype estimation, particularly a tendency to describe squamous cell carcinoma as adenocarcinoma. Thus, although the generated cytological findings contain morphological information useful for diagnosis, they are not always accurate. Therefore, in this study, we introduced a mechanism that compares the image classification results with the generated cytological findings and prompts expert review when inconsistencies are detected.

In the evaluation of LLMs for the Agent Controller, Qwen3.5 models with 9B or more parameters, Qwen3.8 27B, and GPT-oss 20B correctly performed consistency assessment and structured output generation for all images. Regarding the semantic interpretation of generated cytological findings, Qwen3.5 27B and Qwen3.8 27B correctly derived the categories for all evaluated images. Incorrect interpretations by the LLMs were mainly observed for benign findings, with some models interpreting descriptions of columnar epithelial cells and other features as characteristics of adenocarcinoma. Although differences in finding interpretation performance were observed among the models, no monotonic improvement in performance with increasing model size was observed. However, the 27B models demonstrated stable performance, indicating that semantic interpretation of tool outputs and consistency assessment are possible in a zero-shot setting without additional training. Although the conditional execution of the Cancer Type Tool can be implemented using predefined rules, the LLM plays a central role in interpreting generated cytological findings and assessing their semantic consistency with classification results. Thus, the role of the LLM in CytoAgent extends beyond simple rule-based tool selection to the interpretation and integration of diagnostic information.

Evaluation of the effectiveness of the agent system showed that the outputs of the three tools were consistent for approximately 80% of the images, while the remaining 20% were designated for Escalation. Classification accuracy was higher among images judged Consistent than among all evaluated images. Furthermore, 85.3% of the images designated for Escalation contained classification errors, indicating that comparing the outputs of multiple tools could help identify images with a higher likelihood of classification errors. However, although 29 of the 55 misclassified images (52.7%) were identified for Escalation, the remaining 26 images were judged Consistent. Of these, 25 involved cancer subtype misclassification, while only one involved benign–malignant misclassification. These findings suggest that the proposed system has a relatively high ability to detect benign–malignant classification errors, whereas challenges remain in detecting cancer subtype classification errors. An example of an undetected classification error is shown in Fig. 6(d), which presents an image of squamous cell carcinoma. In this case, the Malignancy Tool incorrectly classified the image as benign, and the Finding Tool also generated findings suggestive of a benign condition. Consequently, the agent judged the results to be Consistent. The image contained clusters of cells with relatively small nuclei, exhibiting morphological features that can also be observed in benign cells. Thus, when multiple tools produce incorrect results in the same direction, classification errors cannot be detected solely by assessing consistency among their outputs. Therefore, final review by an Expert remains important even for images judged Consistent. The relatively wide patient-level bootstrap confidence intervals for some metrics, particularly the Error Capture Rate, indicate uncertainty in the performance estimates and highlight the need for further validation using larger datasets.

In this study, we developed a diagnostic support system that integrates multiple AI models for image classification and cytological finding generation through an Agent Controller and cross-checks their analysis results. By coordinating multiple AI models that have traditionally operated independently, the proposed system can detect inconsistencies among their outputs that cannot be identified from the output of an individual model alone, thereby facilitating focused review by an Expert. Furthermore, we demonstrated that multiple analytical processes could be executed as a unified workflow by using an LLM to select tools and interpret their outputs.

This study has several limitations. First, we used a relatively small dataset collected from a single institution, and the generalizability of the proposed system has not been sufficiently evaluated. In future work, it will be necessary to construct a larger pulmonary cytology image dataset collected from multiple institutions and evaluate performance across different institutions and specimen preparation conditions. Second, the Cancer Type Tool showed insufficient accuracy in cancer subtype classification, particularly in distinguishing adenocarcinoma from squamous cell carcinoma. When the classification tool and Finding Tool indicate the same incorrect cancer subtype, the agent cannot detect the misclassification through consistency assessment. Therefore, improving the performance of individual diagnostic support tools is important. The current framework does not implement iterative re-analysis or autonomous correction after detecting inconsistencies, and these capabilities remain topics for future investigation. Third, as a preliminary investigation, we evaluated the agent's consistency assessment and its ability to select cases for expert review, but we did not assess diagnostic accuracy after final expert review or the impact on the time required for diagnosis. In future work, we plan to use multicenter data to evaluate the diagnostic performance of the entire system, including expert review and correction, as well as its potential to reduce the time required for diagnosis.

## 5. Conclusion

In this study, we proposed CytoAgent, an AI agent system that integrates multiple diagnostic support tools for benign–malignant classification, lung cancer subtype classification, and cytological finding generation from pulmonary cytological images. The system uses a local LLM to control tool execution and interpret analysis results, and incorporates a mechanism to support expert review by assessing the consistency between classification results and generated cytological findings.

Evaluation using a pulmonary cytology dataset confirmed that the agent could appropriately perform consistency assessment and cytological finding interpretation. Furthermore, 85.3% of the images designated for Escalation contained classification errors, demonstrating that comparing outputs from multiple tools could help identify images requiring focused expert review. However, some classification results were incorrect even when the tool outputs were consistent, highlighting the importance of final expert review. These findings suggest that the proposed system may be useful for supporting expert diagnosis in pulmonary cytology.

## Author Contributions

Conceptualization, A.T., H.F., and T.T.; methodology, A.T.; software, A.T.; validation, A.T., T.T., Y.K. and N.Y.; formal analysis, A.T.; investigation, A.T., H.F., Y.K., and T.T.; data curation, K.I., Y.K. and N.Y.; writing—original draft, A.T.; writing—review and editing, T.T., K.I. and H.F.; visualization, A.T.; project administration, A.T.; funding acquisition, A.T. All authors reviewed and approved the final version of the manuscript.

## Funding

This research was supported in part by a Grant-in-Aid for Scientific Research (No. 26K15742) from the Japan Society for the Promotion of Science (JSPS), Japan.

## Ethics Approval

This study was approved by the Ethics Review Committee of Fujita Health University (approval number: HM25-561) and the Ethics Review Committee of Meijo University (approval number: 2025-49). The study was conducted in accordance with the Declaration of Helsinki.

## Informed Consent

Informed consent for the use of patient data was obtained through an opt-out procedure at Fujita Health University Hospital. All patient data were anonymized.

## Data Availability

The pulmonary cytology dataset used in this study is not publicly available due to ethical and privacy restrictions concerning patient data. Requests for access to the data and source code may be directed to the corresponding author and will be considered for legitimate research purposes, subject to approval by the relevant institutional review board and applicable institutional regulations.

## Competing Interests

The authors declare no competing interests.